%% file: main.tex
\documentclass[10pt,twocolumn,letterpaper]{article}
\usepackage[T1]{fontenc}
\usepackage{lmodern,mathptmx,amsmath,amssymb,graphicx,booktabs,microtype}
\usepackage[letterpaper,top=.81in,bottom=.84in,left=.75in,right=.75in,columnsep=.30in]{geometry}
\usepackage[font=small,labelfont=bf,labelsep=period]{caption}
\usepackage{titlesec,needspace,placeins}
\usepackage{cite}
\usepackage{xurl,tabularx}
\DeclareCaptionType{algorithm}[Algorithm][List of Algorithms]
\usepackage[hidelinks]{hyperref}
\titleformat{\section}{\large\bfseries}{\thesection.}{.45em}{}
\titleformat{\subsection}{\normalsize\bfseries}{\thesubsection.}{.45em}{}
\titlespacing*{\section}{0pt}{10pt plus 2pt minus 1pt}{4pt}
\titlespacing*{\subsection}{0pt}{7pt plus 1pt}{3pt}
\renewenvironment{abstract}{\begin{center}\large\bfseries Abstract\end{center}\noindent\itshape}{\par}
\input{author-details}
\title{When Gradient Agreement Misleads: Cross-Domain Transfer for Parameter-Efficient Adaptation of Grounding DINO}
\hypersetup{
  pdftitle={When Gradient Agreement Misleads: Cross-Domain Transfer for Parameter-Efficient Adaptation of Grounding DINO},
  pdfauthor={Iliya Jafarizadeh, Amir Mahdi Sajjadi, Sayeh Mirzaei},
  pdfsubject={Matched experiments on Grounding DINO-T}
}
\begin{document}
\raggedbottom
\twocolumn[{\centering\vspace*{4pt}
{\LARGE\bfseries When Gradient Agreement Misleads: Cross-Domain Transfer for Parameter-Efficient Adaptation of Grounding DINO\par}\vspace{7pt}
{\large\studyAuthors\par}\vspace{4pt}
{\small\studyAffiliations\par}\vspace{3pt}
{\small\studyContacts\par}\vspace{12pt}}]
\begin{abstract}
A score can rank matrices well within one module and still misallocate a shared adapter budget across modules. We examine this distinction in Grounding DINO-T using 36 frozen-gradient probes across eight domains and 60 low-rank adaptation (LoRA) runs across four targets. Target Agreement (T-Agree) produced repeatable rankings but allocated only 2.4\% of the adapter budget to the visual backbone. Transferred Agreement (Transfer) improved target average precision (AP) by 2.90 points over T-Agree (95\% paired-seed interval, 2.40--3.40), while COCO AP retention was 0.50 points lower for Transfer. Retention is the change from the frozen detector's AP on the same COCO subset. The exploratory interval across targets included zero for the target AP gain. With the saved gradients held fixed, replacing the root-mean-square divisor with a Frobenius norm changed the allocation more than removing the low-rank projection. Gradient Norm, a target-only control, averaged 0.14 AP below Transfer on matched runs. In an exploratory follow-up on two targets, isolated adapters from the top score third produced lower held-out detection loss than their bottom-third counterparts in all eight within-module pairs after 100 updates with one seed. These experiments distinguish the short-horizon value of the ranking within modules from its performance as a global budget rule.

\end{abstract}
\smallskip
\noindent{\small\textbf{Keywords.} Parameter-efficient fine-tuning, low-rank adaptation,
open-vocabulary detection, adapter placement, gradient agreement, cross-domain transfer.}

\section{Introduction}
Low-rank adaptation (LoRA)~\cite{hu} adds trainable updates to selected weight matrices. Under a shared parameter budget, each selected matrix reduces the capacity available elsewhere. In Grounding DINO-T, the candidates include a text encoder that repeatedly processes the same category prompts and a visual backbone that processes different images on every batch. A scoring rule can therefore face two distinct decisions. It must distinguish matrices within a module and put scores on a comparable scale across modules.

Target Agreement (T-Agree) is a plausible way to make this selection before any optimizer updates. It looks for gradient directions that recur across batches of labeled target images, using a low-rank projection matched to the adapter rank. The score divides the cross-batch inner product by the root-mean-square (RMS) magnitude per weight of the gradient used to fit the projection. A per-weight scale is a natural reference when candidate matrices contain different numbers of weights. Above the numerical floor, a common positive rescaling of the loss changes the scores by a common factor and leaves their order unchanged. Dividing by adapter cost then accounts for the different numbers of trainable parameters required.

\begin{figure}[!t]
\centering\includegraphics[width=.97\columnwidth]{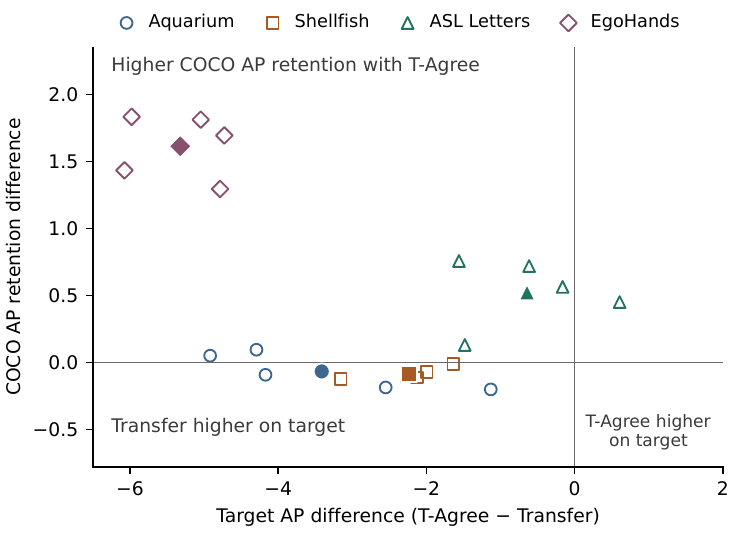}
\caption{\textbf{Target accuracy and retention respond differently to placement.} Open symbols show the 20 task--seed pairs and filled symbols show task means. Both axes report T-Agree minus Transfer in AP points. Negative target differences favor Transfer. Positive COCO AP retention differences favor T-Agree.}
\label{fig:pairs}
\end{figure}

We set a ceiling of 30\% of the cost of adapting all 336 candidates at rank ten. The prespecified primary comparison asked whether T-Agree improved target detection average precision (AP) over Transferred Agreement (Transfer), which ranks candidates using donor domains, while losing less than one point of general-vocabulary COCO AP. T-Agree lost on target AP in 19 of 20 matched comparisons and had higher COCO AP retention on average (Fig.~\ref{fig:pairs}). The four targets form two related dataset pairs, and uncertainty across targets is wider than uncertainty across seeds on these targets. We use the results of that protocol to diagnose why a repeatable proxy gave a poor global allocation. Gradient Norm provides a target-only diagnostic control using the same gradient batches.

\begin{itemize}
\setlength{\itemsep}{1pt}
\item We measure the specialization--retention trade-off under the prespecified comparison and show how much target AP the simpler, target-only Gradient Norm ranking recovers on the matched seeds.
\item We derive the population interpretation of gradient agreement and replay mask selection with fixed gradients and costs to isolate the effects of normalization and projection on the allocation.
\item \parbox[t]{\linewidth}{We compare isolated top- and bottom-third adapters on Aquarium and ASL Letters by held-out loss after 100 updates with one seed.}
\end{itemize}

\section{Related work}
\textbf{Where to adapt.} Surgical fine-tuning shows that the most useful layers to update can depend on the distribution shift~\cite{surgical}, and Moughnieh et al.~\cite{remote} compare module-level LoRA placements in Grounding DINO for referring-expression localization in remote-sensing images. Allocation can also change during training. AdaLoRA redistributes a low-rank budget among weight matrices, and LISA periodically resamples which layers are trainable~\cite{ada,lisa}. We study the decision made before the first optimizer update, using a fixed total budget and a common rank. The selector ranks 336 candidate matrices and chooses which ones receive adapters. Holding the training recipe fixed lets us compare the choices made from target gradients and from a donor archive.

\textbf{Alternative PEFT parameterizations.} Houlsby et al.~\cite{houlsby} insert trainable bottleneck modules into frozen language transformers, and AdaptFormer adds a lightweight parallel bottleneck to vision-transformer blocks~\cite{adaptformer}. Prefix-Tuning learns continuous vectors for attention, Prompt Tuning learns embeddings at the language model input, and Visual Prompt Tuning learns tokens supplied to a frozen visual transformer~\cite{prefix,prompttuning,vpt}. BitFit selects another trainable parameter class by updating biases~\cite{bitfit}. These methods make different choices about what can change during adaptation. Fixing the category prompts and using the same LoRA parameterization throughout isolates the choice of where to place the updates.

Within the low-rank family~\cite{hu}, DoRA separates weight magnitude from direction and adapts the direction with low-rank updates, LoRA+ sets different learning rates for the two factors, and PiSSA initializes the factors from principal singular components of the pretrained weights~\cite{dora,loraplus,pissa}. LoRA-GA uses gradients to initialize the adapter factors, placing the gradient signal directly in the update parameterization~\cite{ga}. QLoRA reduces memory by quantizing the frozen model while training low-rank adapters~\cite{qlora}. VeRA shares a frozen random pair of low-rank factors across layers and learns scaling vectors~\cite{vera}. Appendix~\ref{app:initialization} examines the initial gradient under standard LoRA, where a random factor is part of the initialization and the factors are trainable.

\textbf{Parameter importance and gradient agreement.} Magnitude pruning uses trained weight magnitudes to choose which connections to keep, while movement pruning learns importance scores during fine-tuning~\cite{hanpruning,movementpruning}. Frankle and Carbin~\cite{lotteryticket} show that the trainability of a sparse subnetwork can depend on its initialization. Several criteria make a selection at a fixed set of weights, using connection sensitivity (SNIP), preservation of gradient flow (GraSP), or diagonal Fisher information~\cite{snip,grasp,fish}. These studies motivate testing selection scores through training. In our setting the frozen detector retains all of its connections, and each selected matrix receives a low-rank update. The Gradient Norm control tests a simpler ranking by the norm of the mean gradient per adapter parameter under the same budget.

Chatterjee links gradient coherence across examples to learning directions that many examples share~\cite{chatterjee}, and Liu et al.~\cite{gsnr} study the squared mean gradient relative to its across-example variance. Our score measures signed agreement between distinct batches in a fitted low-rank subspace. The root mean square divisor comes from the fitting batches, so both recurrence and gradient magnitude contribute to the score. Zero-cost proxies similarly use inexpensive measurements before training to rank complete architectures~\cite{zerocost}. Here we rank matrices inside a single frozen detector, then use repeated probes to measure ranking stability and matched adaptation runs to measure downstream utility.

\textbf{What transfers.} Task2Vec uses a probe network's Fisher information to represent datasets~\cite{task2vec}. LEEP estimates how well a source classifier's outputs predict target labels, and LogME evaluates how well features from a pretrained model explain downstream labels~\cite{leep,logme}. These criteria help select among candidate source models or representations for a target. We start with one pretrained detector and use scores from other domains to choose its adapter locations. TaskIT transfers importance estimates from previously tuned language-model tasks and selects adapter locations and ranks under a memory budget~\cite{taskit}. Here the transfer takes the form of dataset-level averages of frozen-gradient percentile ranks, with equal weight for each eligible donor.

Combining information from several tasks can also operate directly on model parameters. Fisher-weighted merging averages checkpoints using parameter-wise Fisher information as weights, and task arithmetic combines weight differences between fine-tuned and pretrained models~\cite{fishermerge,taskarithmetic}. MTLoRA learns task-agnostic and task-specific adapters together for dense vision tasks~\cite{mtlora}. Our procedure shares an adapter placement across targets with the same donor pool. Each target fits its own weights at those locations using a common initialization rule.

Table~\ref{tab:related-selection} contrasts the selection decisions in these studies with the fixed-budget diagnosis here.

\begin{table*}[t]
\centering\small
\setlength{\tabcolsep}{4pt}
\renewcommand{\arraystretch}{1.10}
\caption{\textbf{Selection decisions in related work.} \emph{Domain studied} describes the models or tasks examined. \emph{Retention} refers to evaluation on a detector's general vocabulary with the adapter active.}
\label{tab:related-selection}
\begin{tabularx}{\linewidth}{@{}>{\raggedright\arraybackslash}p{.17\linewidth}>{\raggedright\arraybackslash}p{.19\linewidth}>{\raggedright\arraybackslash}X >{\raggedright\arraybackslash}p{.20\linewidth}>{\raggedright\arraybackslash}p{.18\linewidth}@{}}
\toprule
Work & Selection timing & Signal & Domain studied & Retention\\
\midrule
AdaLoRA~\cite{ada} & During training & Sensitivity and uncertainty & Language models & Not evaluated\\
LISA~\cite{lisa} & During training & Layer sampling & Language models & Not evaluated\\
\mbox{LoRA-GA}\newline\cite{ga} & Initialization & Gradient-based initialization & Language models & Not evaluated\\
SNIP/GraSP\newline\cite{snip,grasp} & Before training & Sensitivity or gradient flow & Image classification & Not evaluated\\
TaskIT~\cite{taskit} & Before target training & Transferred matrix importance & Language models & Not evaluated\\
This study & Before training & Frozen gradients or fixed structural order & Open-vocabulary detection & COCO AP retention\\
\bottomrule
\end{tabularx}
\end{table*}

\textbf{Detection after specialization.} CoOp learns context tokens and CLIP-Adapter adds feature transformations for visual recognition~\cite{coop,clipadapter}. In detection, GLIP formulates recognition as phrase grounding, while Grounding DINO connects its image and text encoders through a feature enhancer and decoder~\cite{glip,grounding}. OWL-ViT uses contrastive image--text pretraining and matches text queries to region representations, and YOLO-World integrates language features into a real-time, one-stage detector~\cite{owlvit,yoloworld}. These architectures expose different locations for weight adaptation. Our study examines one detector with fixed category prompts.

For a detector that serves both specialized and general queries, retention matters with the adapter active. With separate routing, removing the adapter restores the frozen model. Continual-learning methods address retention by matching previous outputs (Learning without Forgetting), penalizing changes to weights important under the Fisher information (EWC), or using output sensitivity to estimate parameter importance with unlabeled examples (Memory Aware Synapses)~\cite{lwf,ewc,mas}. We measure general-vocabulary retention by evaluating the active adapter on a fixed COCO vocabulary~\cite{coco}.

\section{Allocation methods}
\subsection{Candidate matrices and common budget}
We use Grounding DINO-T with a Swin-T backbone and the original BERT text encoder. Candidate attention and feed-forward matrices span the backbone, text encoder, feature enhancer and decoder. Fused projections are eligible as separate logical row slices with independent factors. Table~\ref{tab:matrix-geometry} summarizes the candidate geometry. Table~\ref{tab:notation} collects the notation for selection and normalization. The supplement lists every matrix, its dimensions in increasing order, its family and its parameter cost. Embeddings, normalization parameters, prediction heads and all pretrained weights remain frozen. For a selected matrix with input width $d_i$ and output width $e_i$, let
$W_i\in\mathbb{R}^{e_i\times d_i}$, $A_i\in\mathbb{R}^{r\times d_i}$, and
$B_i\in\mathbb{R}^{e_i\times r}$. The update and its parameter cost are
\begin{equation}
 \Delta W_i=(\alpha/r)B_i A_i,\qquad c_i=r(d_i+e_i).
 \label{eq:lora}
\end{equation}
We fix $r=10$ and $\alpha=20$. Adapting all eligible matrices would require 4,220,160 parameters. Each selector receives a ceiling of 1,266,048 (30\%). We scan its priority order, take each matrix that fits the remaining capacity and skip larger ones. Canonical matrix names break ties.

\begin{table}[htbp]
\centering\small
\setlength{\tabcolsep}{5pt}
\caption{\textbf{Geometry of the eligible weight matrices.} Cost sums the trainable parameters required to adapt every candidate in the zone at rank ten. Medians are over matrices. The root area and aspect factor enter Eq.~\ref{eq:rms-geometry}.}
\label{tab:matrix-geometry}
\begin{tabular}{@{}lrrrr@{}}
\toprule
Zone & Matrices & Total cost & Median $\sqrt{e_i d_i}$ & Median $\frac{\sqrt{e_i d_i}}{e_i+d_i}$\\
\midrule
Swin & 72 & 794,880 & 384 & 0.50\\
BERT & 72 & 1,658,880 & 768 & 0.50\\
Enhancer & 108 & 1,128,960 & 512 & 0.40\\
Decoder & 84 & 637,440 & 256 & 0.50\\
\bottomrule
\end{tabular}
\end{table}

\begin{table}[htbp]
\centering\small
\caption{\textbf{Notation for adapter selection.}}
\label{tab:notation}
\begin{tabularx}{\linewidth}{@{}lX@{}}
\toprule
Symbol & Meaning\\
\midrule
$i,\ j$ & Candidate matrix and batch indices\\
$e_i,\ d_i$ & Output and input widths of candidate matrix $i$\\
$r,\ \alpha$ & LoRA rank and scaling parameter (the update uses $\alpha/r$)\\
$c_i$ & Number of trainable adapter parameters for matrix $i$\\
$N,\ m$ & Labeled training-pool size and number of batches per probe half\\
$S,\ T$ & Fitting and scoring halves, respectively\\
$g_{ij},\ \bar g_{i,S}$ & Batch gradient and mean gradient on the fitting half\\
$V_{i,S}$ & Matrix of the leading right singular vectors of $\bar g_{i,S}$\\
$p_{ij}$ & Scoring gradient projected onto $V_{i,S}$\\
$s_{i,S},\ F_{i,S}$ & Fitting-half RMS and Frobenius divisors, respectively\\
\bottomrule
\end{tabularx}
\end{table}

\subsection{A cross-fitted target score}
T-Agree rewards gradient directions that persist across disjoint batches of target images. At the frozen weights, a probe forms two halves of $m$ batches, four images per batch, without reusing an image within that probe. For a labeled training pool of size $N$, $m=\min(16,\lfloor N/8\rfloor)$. Let $g_{ij}$ be the detection-loss gradient with respect to $W_i$ on batch $j$. From the mean gradient $\bar g_{i,S}$ on the fitting half $S$, take its ten leading right singular vectors to match the available adapter rank as the columns of $V_{i,S}$. For scoring batches in the other half $T$, define
$p_{ij}=g_{ij}V_{i,S}$. The scale is the fitting-half root mean square (RMS) per weight, with a numerical floor,
\begin{equation}
 s_{i,S}=\max\!\left(\frac{\|\bar g_{i,S}\|_F}{\sqrt{e_i d_i}},10^{-12}\right).
\end{equation}
The RMS is the norm of the fitting mean expressed per weight, so each scoring half uses a scale computed from the other half. Scaling by a characteristic magnitude follows the motivation of gradient signal-to-noise criteria. Here the reference is the magnitude of the fitting mean, and the numerator measures signed cross-batch alignment.

The signed agreement score is the mean inner product over distinct ordered pairs, scaled by the fitting-half gradient magnitude,
\begin{equation}
 P_i^{S,T}=\frac{\sum_{j\in T}\sum_{k\in T,\,k\ne j}
                 \langle p_{ij},p_{ik}\rangle_F}
                 {s_{i,S}\,m(m-1)} .
 \label{eq:score}
\end{equation}
The off-diagonal average excludes the squared norms of individual batch gradients. Section~\ref{sec:coherence} gives its population interpretation and distinguishes it from a variance penalty. The score serves a different purpose from the gradient noise scale used to study batch size~\cite{noise}. In practice we sample disjoint batches without replacement from finite pools that may contain related images. We exchange the fitting and scoring halves, average the two scores and divide by the adapter cost $c_i$. When both scales stay above the floor, multiplying the loss by $a>0$ multiplies the numerator by $a^2$ and the divisor by $a$. Every score scales by $a$, which preserves the ranking. The budget rule allows negative scores and places all-zero gradients last. No negative-scoring matrix entered any of the 20 trained T-Agree masks.

The replay in Section~\ref{sec:scale} holds the gradients, adapter costs, and budget rule fixed while varying the numerator's projection and the divisor. It separates the effect of those choices on the mask from the performance of the complete trained policies.

\subsection{Transfer and control policies}\label{sec:policies}
Algorithm~\ref{alg:placement} summarizes scoring and allocation.

\textbf{Transfer.} For each donor probe we convert agreement scores per parameter to percentile midranks, average the ranks within each donor dataset, then give each eligible dataset equal weight. The archive contains one dedicated probe from each adaptation dataset and three from each of the other four domains. We pair Aquarium with Shellfish and ASL Letters with EgoHands, excluding both the target and its paired dataset from the donor pool. Datasets from the same recorded source are also excluded, although all eight sources here were distinct. Each target therefore has six eligible donors, and the two members of each pair receive the same mask. The two donor pools have four datasets in common. Their masks share 69 of the 88 matrices in their union, a parameter-weighted Jaccard overlap of 0.85. Each target learns its own weights at the selected locations.

\textbf{Gradient Norm.} This rule ranks by $\|\bar g_i\|_F/c_i$, using the mean gradient over exactly the same target batches as T-Agree for the three matched seeds. It tests whether a target-only magnitude ranking can recover performance by replacing the projected agreement calculation and its RMS divisor together. It uses neither donor scores nor donor eligibility rules.

\textbf{Architecture.} A fixed rule prioritizes the decoder, enhancer, Swin and BERT in that order, visiting deeper layers first within each zone. Because matrix sizes differ, the common budget accommodated 53--87 matrices for T-Agree, 78 or 79 for Transfer, 117--158 for Gradient Norm and 143 for Architecture. All masks used at least 99.8\% of the budget.

\begin{figure*}[t]
\centering\includegraphics[width=.88\textwidth]{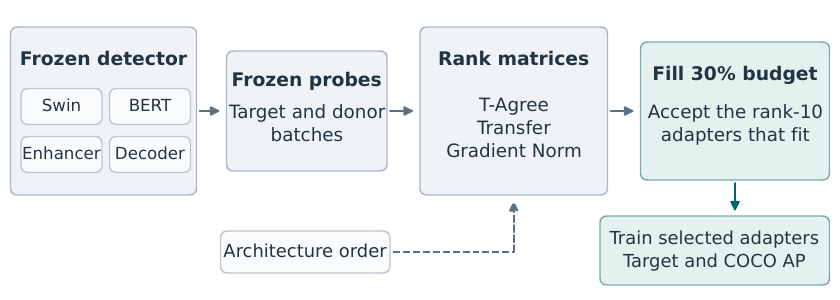}
\caption{\textbf{Allocation and evaluation workflow.} Gradient-based policies rank candidate matrices from frozen target or donor probes. Architecture supplies a fixed order. All policies add rank-ten adapters in priority order under the same 30\% budget, skipping matrices whose adapters would exceed the remaining capacity. Selected adapters are trained for 800 matched updates. Workflow schematic drafted with assistance from OpenAI Codex (GPT-6 / GPT-6.2 series) and refined and verified by the authors.}
\label{fig:workflow}
\end{figure*}

Figure~\ref{fig:workflow} summarizes the procedure.

\begin{algorithm*}[t]
\small
\caption{Frozen scoring and budgeted selection for T-Agree and Transfer}
\label{alg:placement}
\begin{enumerate}
\setlength{\itemsep}{1pt}
\setlength{\topsep}{2pt}
\item Split each probe into disjoint halves $S$ and $T$ of $m$ four-image batches.
\item \textbf{For each matrix} $i$, compute frozen gradients and set $c_i=10(e_i+d_i)$.
\item \hspace*{1em}\textbf{For each direction} $(S,T)$ and $(T,S)$:
\item \hspace*{2em}Fit the ten leading right singular vectors of the fitting mean.
\item \hspace*{2em}If the fitting mean is zero, use the first ten coordinate directions.
\item \hspace*{2em}Project each scoring gradient onto the fitted basis.
\item \hspace*{2em}Average inner products over distinct ordered scoring-batch pairs.
\item \hspace*{2em}Divide by the fitting-half RMS per weight, floored at $10^{-12}$.
\item \hspace*{1em}Average the two directional scores and divide by $c_i$.
\item T-Agree orders the target probe scores, placing all-zero gradients last.
\item Transfer takes percentile midranks of scores within each eligible probe.
\item For Transfer, average ranks within each donor, then equally across donors.
\item \textbf{For each matrix} by descending priority, with ties broken by name:
\item \hspace*{1em}Add it if its cost fits the remaining budget, initially $0.30\sum_i c_i$.
\end{enumerate}
\end{algorithm*}

\section{Experiments}
\subsection{Detection tasks and metrics}
We used eight Object Detection in the Wild (ODinW) configurations distributed with GLIP~\cite{glip}. Two aquatic and two hand-related tasks supplied the trained comparisons (Table~\ref{tab:data}). AerialDrone, BCCD, Pothole and ThermalDogs contributed frozen probes. We capped each official training pool at 1,000 images, first covering labels using inverse-frequency weights and then filling any remaining slots in deterministic seeded hash order.

\begin{table}[htbp]
\centering
\caption{\textbf{Evaluation sets and frozen baselines.} Training counts describe the target pools. Groups are distinct evaluation source clusters. AP uses IoU thresholds 0.50 to 0.95. Shellfish is ShellfishOpenImages and EgoHands is EgoHands-Specific. The probe-only datasets abbreviated in the text and Appendix~\ref{app:evidence} are AerialMaritimeDrone (large), shown as AerialDrone, and ThermalDogsAndPeople, shown as ThermalDogs.}
\label{tab:data}
\small\setlength{\tabcolsep}{3pt}
\begin{tabular*}{\columnwidth}{@{\extracolsep{\fill}}lrrrrr@{}}
\toprule
Dataset & Train & Eval. & Groups & Classes & AP\\
\midrule
Aquarium & 448 & 190 & 190 & 7 & 19.86\\
Shellfish & 407 & 173 & 173 & 3 & 38.56\\
ASL Letters & 1,000 & 212 & 210 & 26 & 1.90\\
EgoHands & 1,000 & 215 & 10 & 4 & 0.27\\
COCO subset & --- & 700 & 700 & 78 & 47.78\\
\bottomrule
\end{tabular*}
\end{table}

For target evaluation we pooled the deduplicated validation and test splits. We fixed the prompts, splits and final-checkpoint rule before scoring. Training and target evaluation shared no identified source groups or images with matching file or decoded-pixel hashes. The distinction matters for EgoHands, where 215 evaluation frames represent only ten source groups. For retention we selected 700 COCO val2017 images using annotations, after screening for exact matches with ODinW images and potential near duplicates. Selection favored images that added source groups for the largest number of underrepresented categories, breaking ties by rarity and seeded order. We scored the 78 categories with positives in at least ten source groups. Toaster and hair drier fell below that threshold.

Target accuracy is bounding-box AP on a 0--100 scale, averaged over IoU thresholds 0.50 to 0.95. COCO AP retention is the adapted detector's AP minus the frozen detector's AP on the same COCO subset. A positive difference between two methods' retention values means the first retained more AP, even if both degraded. We report pooled AP50 and test-only AP as secondary target outcomes.

\begin{figure*}[t]
\centering\includegraphics[width=.88\textwidth]{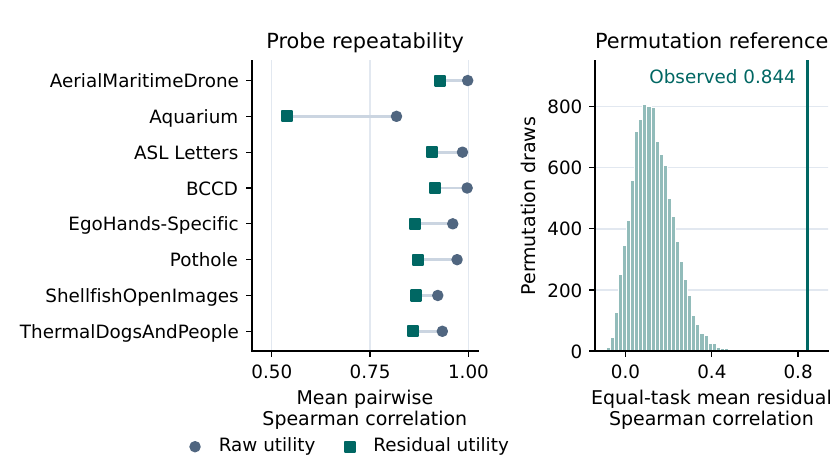}
\caption{\textbf{Frozen allocation ranks repeat within domains.} Left, mean of the three pairwise probe correlations for each domain, before and after subtracting the same-replicate donor mean rank. Right, whole-vector permutations within probe-size strata. The vertical line marks the observed equal-domain mean. The reference preserves within-vector structure and conditions on the observed pools and exclusion graph.}
\label{fig:atlas}
\end{figure*}

\subsection{Training and inference}\label{sec:training-inference}
All 60 adapters completed 800 optimizer steps with a logical batch of four images split evenly across two NVIDIA T4 GPUs. We used FP32 with activation checkpointing. The common recipe uses a Kaiming-uniform $A_i$, zero $B_i$, no adapter dropout, AdamW with $(\beta_1,\beta_2)=(0.9,0.999)$, weight decay 0.01 and gradient clipping at norm 1. The learning rate increases linearly for 40 updates to $10^{-4}$, then decays by a cosine schedule. Images are resized to a short side of 800 pixels with a maximum long side of 1,333. The final decoder loss combines focal classification, box $\ell_1$ and generalized IoU terms with weights 2, 5 and 2, normalized by the logical batch's nonignored box count with a floor of one.

T-Agree and Transfer use seeds 42, 100, 2026, 3407 and 8191 on each task, with the first three also used for Gradient Norm and the first two for Architecture. The design concentrates training runs on the prespecified primary comparison. The three-seed Gradient Norm control tests the same target probes on a matched subset, and the two-seed Architecture runs provide a descriptive structural reference shared by all four policies. Within a task and seed, the methods see the same images and flips in the same order. Any matrix common to two masks also has the same initial factors. We use one learning-rate schedule throughout and evaluate each adapter after its final update.

Prompts consist of category phrases separated by periods, with a final period after the last phrase. EgoHands uses \emph{myleft. myright. yourleft. yourright.}, and ASL uses one phrase per letter in two chunks (A--W and X--Z). For each category and detector query, we average the sigmoid probabilities of its positive prompt tokens, rank predictions across chunks and keep the top 300 per image without thresholding or nonmaximum suppression. After restoring original image coordinates and category IDs, we evaluate with the COCO bounding-box metric over all areas, with maximum detections of 1, 10 and 100. Reported AP uses 100. The supplement lists every prompt, token span and category ID.

\subsection{Frozen rank repeatability}
Three frozen probes per domain measure how much of a domain's ranking recurs after accounting for donor preferences. Within each replicate, we subtract the eligible donors' mean percentile rank from the target rank for each matrix. We compute Spearman correlations for the three resulting pairs of rankings, average within each domain, and then average equally across domains. Recomputing the donor mean in each replicate avoids sharing a noisy reference across probes. Of the 36 unique probes, 24 enter this repeatability analysis, eight supply the fourth and fifth target seeds, and four serve only the donor archive.

The conditional reference holds the first replicate fixed and independently permutes whole task vectors in the other two within groups of equal batch count. Each of 10,000 draws preserves the within-vector ordering and reconstructs the donor averages. Only AerialDrone has $m=6$ and thus remains fixed. The seven other domains have $m=16$.

\begin{table*}[t]
\centering
\caption{\textbf{Target detection and absolute change in COCO AP.} Entries give mean $\pm$ sample SD over the indicated seeds. Columns with different seed counts cannot be subtracted for a matched comparison. Retention is measured relative to the same frozen detector (47.78 AP). Read paired effects from unrounded, seed-matched outcomes in Table~\ref{tab:uncertainty}.}
\label{tab:performance}
\small\setlength{\tabcolsep}{3pt}
\begin{tabular*}{.94\textwidth}{@{\extracolsep{\fill}}lrrrr@{}}
\toprule
Task & \shortstack{T-Agree\\($n=5$)} & \shortstack{Transfer\\($n=5$)} & \shortstack{Grad. Norm\\($n=3$)} & \shortstack{Architecture\\($n=2$)}\\
\midrule
\multicolumn{5}{l}{\emph{Pooled target AP}}\\
Aquarium & $46.2 \,\pm\, 1.4$ & $49.6 \,\pm\, 0.3$ & $50.8 \,\pm\, 1.0$ & $36.6 \,\pm\, 0.5$\\
Shellfish & $56.6 \,\pm\, 0.7$ & $58.8 \,\pm\, 0.3$ & $57.1 \,\pm\, 0.3$ & $47.2 \,\pm\, 2.3$\\
ASL Letters & $9.9 \,\pm\, 0.6$ & $10.5 \,\pm\, 0.6$ & $9.0 \,\pm\, 0.7$ & $8.8 \,\pm\, 1.0$\\
EgoHands & $65.8 \,\pm\, 0.7$ & $71.1 \,\pm\, 0.1$ & $72.0 \,\pm\, 0.2$ & $69.5 \,\pm\, 0.2$\\
\midrule
\multicolumn{5}{l}{\emph{Change from frozen COCO AP}}\\
Aquarium & $-0.03 \,\pm\, 0.13$ & $0.03 \,\pm\, 0.04$ & $-0.32 \,\pm\, 0.32$ & $-1.69 \,\pm\, 0.32$\\
Shellfish & $-0.02 \,\pm\, 0.03$ & $0.06 \,\pm\, 0.05$ & $-0.21 \,\pm\, 0.02$ & $-0.41 \,\pm\, 0.02$\\
ASL Letters & $-0.66 \,\pm\, 0.08$ & $-1.19 \,\pm\, 0.27$ & $-0.87 \,\pm\, 0.09$ & $-3.03 \,\pm\, 0.32$\\
EgoHands & $-0.40 \,\pm\, 0.22$ & $-2.01 \,\pm\, 0.15$ & $-1.92 \,\pm\, 0.23$ & $-3.84 \,\pm\, 0.34$\\
\bottomrule
\end{tabular*}
\end{table*}

\subsection{Paired effects and decision rule}
For each task $d$ and seed $s$, let $D_{ds}$ be T-Agree minus Transfer on the metric of interest. The frozen COCO baseline cancels in a paired retention difference. The equal-task mean difference and its estimated seed variance are
\begin{equation}
 \widehat{\Delta}=\tfrac14\sum_{d=1}^{4}\bar D_d,\qquad
 \widehat{\mathrm{Var}}(\widehat{\Delta})=
 \tfrac1{16}\sum_{d=1}^{4}s_d^2/n_d ,
 \label{eq:effect}
\end{equation}
where $s_d^2$ is the within-task variance of the paired differences and $n_d$ is the number of matched seeds. We calculate seed intervals using Welch--Satterthwaite degrees of freedom, conditional on the four tasks and donor archive. Across seeds, T-Agree varies its probe along with initialization and image order, whereas Transfer reuses its mask.

The primary test required both one-sided 95\% lower bounds for T-Agree minus Transfer to exceed prespecified thresholds of zero for target AP and $-1$ for retention. The one-point tolerance represents the average loss considered acceptable in exchange for reusing a ranking. For the secondary noninferiority test, which asks whether Transfer's possible losses are within the chosen tolerance on both metrics, both one-sided upper bounds must fall below the tolerance. Equivalence asks whether either method's advantage is small enough to fall within the same tolerance, so both central 90\% seed intervals must lie within the symmetric margins~\cite{lakens}. We also report sensitivity to half-point and two-point tolerances.

We assess sensitivity to evaluation-set composition by resampling source clusters 5,000 times. Each task uses the same target draw for all methods and seeds, and all tasks share one COCO draw per replicate. After assigning fresh image IDs to repeated observations, we recompute AP and report the central 90\% range among draws with positives for every required category on both metrics. This range describes variation in the evaluation sample with the models fixed.

\section{Results}
\subsection{Repeatability and the target AP deficit}
Across eight domains, mean residual rank correlation was 0.84 for T-Agree and 0.87 for Gradient Norm. T-Agree exceeded the maximum of 0.61 in the conditional permutation reference (Fig.~\ref{fig:atlas}). In the four domains with less than 30\% mean image overlap, correlations averaged 0.80 and 0.79, respectively. Appendix~\ref{app:evidence} reports the other repeatability checks.

\begin{table*}[t]
\centering\small\setlength{\tabcolsep}{3pt}
\caption{\textbf{Equal-task effects and two sources of uncertainty.} Differences are first computed within each task and seed. Seed intervals hold the evaluation set fixed. Source ranges hold the trained models fixed and summarize the central 90\% of jointly supported cluster draws. All values are AP points.}
\label{tab:uncertainty}
\begin{tabular*}{.94\textwidth}{@{\extracolsep{\fill}}lrrrr@{}}
\toprule
Metric & Pairs & Mean & 95\% seed interval & 90\% source range\\
\midrule
\multicolumn{5}{l}{\emph{T-Agree minus Transfer}}\\
Target AP & 20 & $-2.90$ & $[-3.40,-2.40]$ & $[-3.52,-2.38]$\\
COCO AP retention & 20 & $+0.50$ & $[+0.40,+0.59]$ & $[+0.42,+0.62]$\\
\multicolumn{5}{l}{\emph{Gradient Norm minus Transfer}}\\
Target AP & 12 & $-0.14$ & $[-0.56,+0.27]$ & $[-0.67,+0.21]$\\
COCO AP retention & 12 & $-0.05$ & $[-0.20,+0.11]$ & $[-0.15,+0.06]$\\
\multicolumn{5}{l}{\emph{T-Agree minus Gradient Norm}}\\
Target AP & 12 & $-2.77$ & $[-3.18,-2.36]$ & $[-3.34,-2.15]$\\
COCO AP retention & 12 & $+0.56$ & $[+0.38,+0.74]$ & $[+0.46,+0.71]$\\
\bottomrule
\end{tabular*}
\end{table*}

All four policies improved mean target AP over the frozen detector. Transfer led T-Agree in 19 of 20 pairs, with task-mean gaps from 0.64 AP on ASL Letters to 5.32 on EgoHands (Tables~\ref{tab:performance} and~\ref{tab:secondary}).

\begin{table*}[t]
\centering\small
\caption{\textbf{Paired differences by task.} All entries are T-Agree minus Transfer in AP points, averaged over five matched seeds. Intervals use the within-task paired seed SD and Student $t$ with 4 df. A dash denotes undefined vocabulary support.}
\label{tab:secondary}
\setlength{\tabcolsep}{2.5pt}
\begin{tabular*}{.94\textwidth}{@{\extracolsep{\fill}}lrrrrrr@{}}
\toprule
& Target & Target & COCO & COCO & Target & Test-only\\
Task & AP & 95\% interval & retention & 95\% interval & AP50 & AP\\
\midrule
Aquarium & $-3.41$ & $[-5.33,-1.49]$ & $-0.07$ & $[-0.23,+0.10]$ & $-5.03$ & $-4.30$\\
Shellfish & $-2.23$ & $[-2.94,-1.53]$ & $-0.08$ & $[-0.14,-0.03]$ & $-3.05$ & $-2.00$\\
ASL Letters & $-0.64$ & $[-1.78,+0.49]$ & $+0.52$ & $[+0.21,+0.84]$ & $-0.83$ & ---\\
EgoHands & $-5.32$ & $[-6.13,-4.51]$ & $+1.61$ & $[+1.32,+1.91]$ & $-1.17$ & $-5.92$\\
\bottomrule
\end{tabular*}
\end{table*}

\subsection{What the matched policies establish}
Against the prespecified primary comparator, T-Agree averaged 2.90 AP below Transfer on target and 0.50 points above it in COCO AP retention (Table~\ref{tab:uncertainty}). It cleared the retention threshold but failed the joint primary criterion on target AP. Transfer met the secondary noninferiority criterion at the one- and two-point margins. Equivalence failed at every margin (Appendix~\ref{app:evidence}). Only 4,652 of 5,000 source-cluster draws retained positives for all categories on both metrics, with the remaining draws each losing at least one ASL letter. Across tasks the exploratory 95\% intervals were $[-6.04,+0.24]$ on target and $[-0.77,+1.76]$ on COCO (Appendix~\ref{app:models}).

On the 12 matched pairs, Gradient Norm gained 2.77 target AP over T-Agree (95\% seed interval 2.36--3.18) using the same probe batches. The target-only control averaged $-0.14$ AP relative to Transfer (95\% seed interval $[-0.56,+0.27]$). It uses only target data for placement. This comparison measures the combined change in scoring. The following replays isolate projection and normalization at selection time.

\subsection{Why the score gives BERT priority}
\label{sec:coherence}
For one matrix and one scoring half, write $p_j$ for the projected gradient on batch $j$, $\bar p$ for its mean, and $D=m^{-1}\sum_j\|p_j-\bar p\|_F^2$ for its dispersion. The signed numerator in Eq.~\ref{eq:score}, after averaging over distinct pairs, is
\begin{equation}
 \frac{\sum_{j\ne k}\langle p_j,p_k\rangle_F}{m(m-1)}
 =\|\bar p\|_F^2-\frac{D}{m-1}.
 \label{eq:dispersion}
\end{equation}
Equation~\ref{eq:dispersion} holds for any observed gradients. Its population interpretation requires a sampling assumption. Condition on the fitting half and its projection. Suppose the $m>1$ scoring gradients are independent draws with common projected mean $\mu$ and finite covariance $\Sigma$ of the vectorized projected gradient. Under this model,
\[
  \mathbb{E}\|\bar p\|_F^2=\|\mu\|_F^2+\frac{\mathrm{tr}(\Sigma)}{m},
  \qquad
  \mathbb{E}D=\frac{m-1}{m}\mathrm{tr}(\Sigma).
\]
In expectation, the dispersion term in Eq.~\ref{eq:dispersion} cancels the sampling variance in the squared sample mean. The off-diagonal average thus estimates $\|\mu\|_F^2$ without an explicit population-variance penalty. At a fixed \emph{observed} mean, a larger $D$ lowers the measured numerator. When sampling without replacement or dependence among images induces cross-batch covariance, its trace contributes to the expected off-diagonal average. The sample identity still applies to every replay.

To compare branches, define the mean squared batch norm $E=m^{-1}\sum_j\|p_j\|_F^2$ and agreement $C$ as the off-diagonal average divided by $E$ when $E>0$. The per-parameter score on this half is $CE/(s_{i,S}c_i)$. The same decomposition applies before projection by replacing $p_j$ with $g_j$.

In the fixed-prompt protocol, BERT receives the same category-token sequence within each prompt chunk, while Swin processes a different batch of images. BERT gradients still depend on those images through the detection loss. Across 20 target probes, mean full-gradient agreement was 0.47 in BERT and 0.13 in Swin, a 3.6-fold difference before projection (Table~\ref{tab:energy}). The ten fitted directions retained 99.3\% of BERT's scoring-half gradient energy and 57.0\% of Swin's. The fitting fractions use the fitting-half mean gradient, and the scoring fractions pool the squared norms of individual scoring batches. Both are averaged over matrices, halves, and probes.

\begin{table}[htbp]
\centering\small
\caption{Gradient energy captured by ten directions and normalized cross-batch agreement $C$. Values average equally over matrices, scoring halves and target probes.}
\label{tab:energy}
\begin{tabular}{lrrrr}\toprule
 & \multicolumn{2}{c}{Energy (\%)} & \multicolumn{2}{c}{Agreement $C$}\\
Zone & Fitting & Scoring & Full & Projected\\\midrule
Swin & 83.5 & 57.0 & 0.13 & 0.18\\
BERT & 99.8 & 99.3 & 0.47 & 0.47\\
Enhancer & 97.1 & 88.0 & 0.34 & 0.37\\
Decoder & 98.1 & 88.4 & 0.30 & 0.32\\\bottomrule
\end{tabular}
\end{table}

Under the shared budget, the trained T-Agree masks allocated 72.7\% of adapter parameters to BERT and 2.4\% to Swin (Table~\ref{tab:placements}). For comparison, 1,000 random priority orders under the same budget had median shares of 39\% for BERT (central 90\% range 30--49\%) and 19\% for Swin (13--26\%). Transfer allocated 67.7\% to BERT and 12.2\% to Swin. Gradient Norm, which uses the same target gradients in the matched comparison, allocated 34.1\% and 17.3\%. Both trained agreement policies favored BERT. The target rule gave Swin the smallest share among the gradient-based policies. The Transfer rule (Section~\ref{sec:policies}) applies the agreement score to donor probes and averages their percentile midranks over six eligible domains, so a donor contributes rank positions on a common scale. In mask replay, omitting the ThermalDogs donor reduced Transfer's Swin share from 13.1\% to 1.6\% on the aquatic tasks and from 11.3\% to 1.4\% on the hand tasks. The additional backbone capacity in Transfer's masks depends on the donor mix. Gradient Norm uses only target gradients, so this donor sensitivity is absent by construction. The effect of percentile conversion also depends on the pool (Appendix~\ref{app:evidence}).

\begin{table*}[t]
\centering\small\setlength{\tabcolsep}{2pt}
\caption{\textbf{Budget allocation across the 60 trained adapters.} Architectural zone and matrix family are separate partitions. Columns report mean percentages of each mask's realized parameter cost. QKV includes input and value projections in fusion and deformable attention. Other attention includes output, attention-weight and sampling-offset projections. Size is the mean per-mask cost per selected matrix in thousands of adapter parameters.}
\label{tab:placements}
\begin{tabular*}{.94\textwidth}{@{\extracolsep{\fill}}lrrrrrrrr@{}}
\toprule
 &\multicolumn{4}{c}{Architectural zone (\%)} &\multicolumn{3}{c}{Matrix family (\%)} & Size\\
\cmidrule(lr){2-5}\cmidrule(lr){6-8}
Selector & Swin & BERT & Enhancer & Decoder & QKV & \shortstack{Other\\attention} & \shortstack{Feed-\\forward} & (k)\\
\midrule
T-Agree & 2.4 & 72.7 & 13.2 & 11.8 & 18.2 & 11.7 & 70.1 & 18.1\\
Transfer & 12.2 & 67.7 & 13.0 & 7.1 & 20.8 & 13.5 & 65.7 & 16.1\\
Gradient Norm & 17.3 & 34.1 & 25.7 & 22.9 & 32.7 & 29.5 & 37.8 & 8.9\\
Architecture & 0.0 & 0.0 & 49.6 & 50.4 & 37.0 & 24.2 & 38.8 & 8.9\\
\bottomrule
\end{tabular*}
\end{table*}

\subsection{Normalization changes the allocation more than projection}
\label{sec:scale}
The RMS divisor has an exact size dependence. Let the Frobenius divisor with the corresponding floor be
\[
 F_{i,S}=\max(\|\bar g_{i,S}\|_F,10^{-12}\sqrt{e_i d_i}).
\]
Then $s_{i,S}=F_{i,S}/\sqrt{e_i d_i}$, so the RMS score per adapter parameter multiplies the numerator by
\begin{equation}
 \frac{1}{s_{i,S}c_i}
 =\frac{\sqrt{e_i d_i}}{r(e_i+d_i)}\frac{1}{F_{i,S}} .
 \label{eq:rms-geometry}
\end{equation}
With both rules dividing by $c_i$, switching from Frobenius to RMS multiplies each signed score by exactly $\sqrt{e_i d_i}$ (median 768 in BERT and 384 in Swin, a twofold difference), while the combined cost-and-RMS geometric factor $\sqrt{e_i d_i}/(e_i+d_i)$ depends only on aspect ratio and has a median of 0.50 in both zones (Table~\ref{tab:matrix-geometry}). The multiplier is relative to each matrix's own Frobenius score. It makes negative scores more negative, and the ranking still depends on each matrix's numerator, fitting norm and adapter cost. In the 20 probes, the mean Spearman correlation between per-parameter score and matrix area was $+0.30$ for T-Agree and $-0.33$ for Gradient Norm.

We replayed the greedy budget rule on the saved probe scores with both divisors, using the projected or full gradient in the numerator (Table~\ref{tab:score-replay}). Other inputs to selection, including the candidate costs and tie-breaking, stayed fixed. Each replay of the original rule recovered its saved mask exactly. The overlap measure is the adapter cost in the intersection divided by the cost in the union.

\begin{table}[htbp]
\centering\small
\caption{\textbf{Score interventions on the same 20 target probes.} Means across probes. In the \emph{no RMS} variants, $s_{i,S}=1$ and the pairwise mean is divided only by $c_i$. Overlap is relative to the observed T-Agree mask for each probe. The final three columns are budget shares in percent.}
\label{tab:score-replay}
\setlength{\tabcolsep}{3pt}
\begin{tabular}{lrrrrr}
\toprule
Score variant & Count & Overlap & BERT & Swin & FFN\\
\midrule
Projected RMS & 72.3 & 1.00 & 72.7 & 2.4 & 70.1\\
Full RMS & 72.6 & 0.99 & 72.2 & 2.6 & 70.0\\
Projected Frobenius & 128.5 & 0.48 & 43.1 & 7.0 & 43.6\\
Full Frobenius & 130.4 & 0.47 & 41.8 & 8.0 & 43.0\\
Projected, no RMS & 96.9 & 0.71 & 57.8 & 4.8 & 61.2\\
Full, no RMS & 99.0 & 0.70 & 56.6 & 6.0 & 60.0\\
\bottomrule
\end{tabular}
\end{table}

Changing the divisor under projection moved the mask more than removing projection under RMS on all 20 probes. Swin's share increased under Frobenius on 19 of 20 probes with either numerator. Feed-forward share fell from 70.1\% to 43.6\% with projection and to 43.0\% with full gradients. This crossed replay localizes the large allocation change to normalization. It also shows why the unequal projection energy across branches is insufficient to explain the observed mask: under RMS, the full gradients reproduce nearly all of its weighted selection. The replays measure allocation, while the trained control policies measure accuracy. Across the 20 target probes, the mean Spearman correlation between the projected RMS and Frobenius scores was 0.91 when each zone was ranked separately (equal weight per probe and zone), and 0.87 when all 336 matrices were ranked together in each probe. Thus the divisors agreed more closely within zones than when ranks compared candidates across zones.

\subsection{The selected subspace and the first LoRA update}
T-Agree fits its projection before training and uses it only to rank candidates. At initialization the adapter update is $(\alpha/r)BA$ with $B=0$. Writing $g$ for the frozen weight gradient and $k=\alpha/r$, the initial gradients are $\nabla_A L=0$ and $\nabla_B L=kgA^\top$. For the independent uniform draws of $A$ on $[-1/\sqrt{d_i},1/\sqrt{d_i}]$, $\mathbb E[A^\top A]=rI/(3d_i)$. The expected squared gradient of the trainable factor is therefore
\begin{equation}
 \mathbb E_A\|\nabla_B L\|_F^2
 =k^2\frac{r}{3d_i}\|g\|_F^2 .
 \label{eq:init-main}
\end{equation}
The expectation depends on full gradient energy and input width. Using the pooled mean probe gradient as $g$, we filled the budget by the corresponding energy per adapter parameter, $\|\bar g_i\|_F^2/(d_i c_i)$. Its masks overlapped by 0.70 with Gradient Norm and 0.43 with T-Agree across the 20 probes. For a small plain gradient-descent step, multiplying Eq.~\ref{eq:init-main} by the learning rate gives the expected first-order loss decrease. The AdamW step used in training also depends on coordinate magnitudes and global clipping (Appendix~\ref{app:initialization}). The overlap quantifies how the rankings differ at initialization.

\subsection{How the allocation relates to accuracy}
Within the 20 T-Agree--Transfer pairs, we subtracted each task's mean difference from both AP and Swin share. Each one-percentage-point increase in relative Swin share was associated with 0.28 target AP in the same direction ($r=0.64$). Omitting one task at a time left positive slopes of 0.15--0.30 AP per percentage point, with the lowest slope and correlation ($r=0.24$) when Aquarium was omitted. Across all 60 runs centered within task and seed, Swin share was the strongest single predictor of target AP among the recorded mask properties. Because each policy changes several mask properties together, these regressions cannot identify the effect of reallocating parameters to Swin. The fitted slope was 3.20 AP per ten percentage points of Swin share ($R^2=0.50$). The joint model, which also included BERT share, feed-forward share, and matrix count, gave a Swin slope of 3.69 and an overall $R^2$ of 0.67 (Appendix~\ref{app:models}).

On EgoHands, T-Agree allocated 0.3\% to Swin and Transfer allocated 11.3\%. Transfer's AP advantage increased from 1.17 points at IoU 0.50 to 4.99 at 0.75 and 15.86 at 0.85. At one confidence threshold, Transfer also matched about 31 more hands per 215 frames and produced fewer wrong-class detections (Appendix~\ref{app:evidence}). The gap was largest where accurate box alignment mattered most. Each comparison changes the trained mask as a whole. On the two seeds common to all four policies, Architecture spent 0.0\% on Swin and had the lowest target AP on Aquarium (36.6) and Shellfish (47.2), consistent with the paired association (Tables~\ref{tab:performance} and~\ref{tab:placements}).

\subsection{Retention and effective update size}
For each final adapter we measured the effective update norm, with
$\|\Delta W\|_F^2=(\alpha/r)^2\sum_i\mathrm{tr}[(B_i^\top B_i)(A_iA_i^\top)]$.
On ASL and EgoHands, T-Agree had smaller updates than Transfer (mean paired norm ratios of 0.96 and 0.84) and retained 0.52 and 1.61 more COCO AP, respectively. Without EgoHands the equal-task retention lead fell from 0.50 to 0.12 AP. On Aquarium and Shellfish, the paired norm ratios were 1.09 and 1.02 and Transfer led on both target and COCO AP. Retention therefore covaried with the size of the effective update across these tasks. Within tasks the paired association between Swin share and retention was weak ($r=-0.10$).

Over the final 50 updates, T-Agree also had higher mean training loss than Transfer on every task for the seeds common to all four policies (Fig.~\ref{fig:trajectories}). The training loss tracks fit on the observed task batches. The detection metrics quantify how that fit translated into detection accuracy on target and general categories.

\subsection{Agreement within modules: an exploratory isolated-adapter experiment}\label{sec:isolated}
We designed this follow-up after the core results were available. For Aquarium and ASL Letters, probe~1 ranked matrices by agreement per adapter parameter within each of four architectural zones (Swin, BERT, enhancer, and decoder). We drew one matrix from each zone's top third and one from its bottom third, yielding eight matrices per task. We used the mean score from probes~2 and~3 for prediction. The scoring probes shared 32 and 43 training images with the selection probe on Aquarium and 16 and 17 on ASL Letters. The comparison therefore uses separate probe draws with partial overlap.

We trained one rank-ten adapter per run for 100 optimizer updates with seed~42 and a five-update warm-up, holding training order fixed within each task. For each task, we evaluated the frozen model and all eight adapters on the same 128 held-out images. The short-horizon outcome was the decrease in final-decoder detection loss relative to the frozen model, with loss accumulated across images and prompt chunks and normalized by the number of nonignored boxes. We report both that decrease and its value per trainable adapter parameter.

\begin{table*}[t]
\centering\small\setlength{\tabcolsep}{3pt}
\caption{\textbf{Held-out loss reduction for isolated adapters.} Low and high denote selection from the bottom and top thirds within an architectural zone. Positive values indicate improvement over the frozen baseline.}
\label{tab:single-block}
\begin{tabular}{lrrrr}
\toprule
& \multicolumn{2}{c}{Loss reduction} & \multicolumn{2}{c}{Per parameter ($\times 10^5$)}\\
\cmidrule(lr){2-3}\cmidrule(lr){4-5}
Zone & Low & High & Low & High\\
\midrule
\multicolumn{5}{@{}l}{\emph{Aquarium}}\\
Swin & $-0.00282$ & $-0.00019$ & $-0.029$ & $-0.002$\\
BERT & $-0.00075$ & $+0.00648$ & $-0.005$ & $+0.042$\\
Enhancer & $-0.00292$ & $+0.00661$ & $-0.057$ & $+0.052$\\
Decoder & $-0.00046$ & $+0.01399$ & $-0.009$ & $+0.273$\\
\midrule
\multicolumn{5}{@{}l}{\emph{ASL Letters}}\\
Swin & $+0.00255$ & $+2.02851$ & $+0.033$ & $+42.261$\\
BERT & $+1.00287$ & $+1.97460$ & $+6.529$ & $+12.855$\\
Enhancer & $+0.35236$ & $+2.56589$ & $+2.753$ & $+50.115$\\
Decoder & $+0.02684$ & $+0.78744$ & $+0.699$ & $+15.380$\\
\bottomrule
\end{tabular}
\end{table*}

In every task--module pair, the matrix selected from the top third yielded lower held-out loss than its bottom-third counterpart, and the ordering also held for loss reduction per parameter (Table~\ref{tab:single-block}). On Aquarium, both Swin adapters finished above the frozen baseline: the higher-ranked matrix incurred the smaller loss increase. Across the eight selected matrices per task, the cost-normalized prediction from probes~2 and~3 had a Spearman correlation of 0.90 with gain per parameter on Aquarium and 0.98 on ASL Letters.

\begin{figure*}[t]
\centering\includegraphics[width=.88\textwidth]{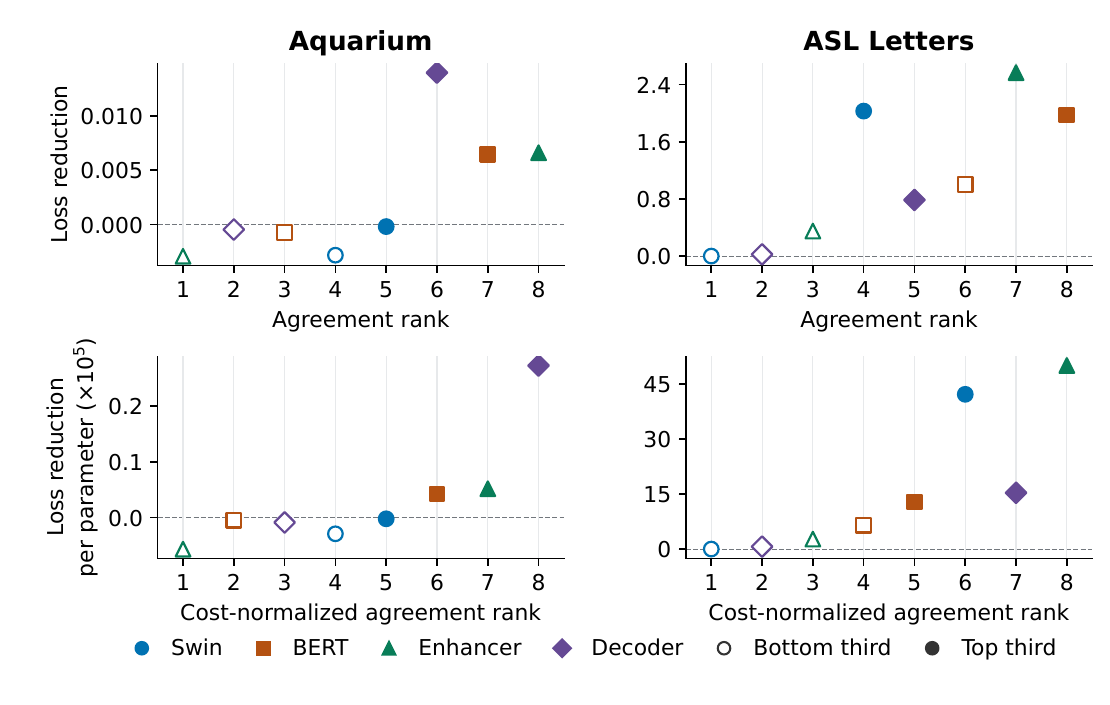}
\caption{\textbf{Frozen agreement and isolated held-out loss gains.} Points show the eight selected blocks per task, ranked from lowest to highest by the mean of probes~2 and~3. The top row shows the agreement score before division by adapter cost and the raw loss reduction. The bottom row shows cost-normalized agreement and loss reduction per trainable parameter. Filled and hollow markers denote blocks drawn from the top and bottom thirds of the selection-probe ranking, respectively. Dashed lines mark zero change from the frozen model.}
\label{fig:single-block}
\end{figure*}

The frozen loss was 1.5800 on Aquarium and 30.6415 on ASL Letters. The best selected blocks lowered it to 1.5660 (decoder) and 28.0756 (enhancer), respectively. Full-gradient agreement gave the same two correlations. The Gradient Norm correlations were 0.60 and 0.98. Figure~\ref{fig:single-block} shows every measured block. Given the choice of score extremes, two tasks, and one seed, we interpret these correlations as descriptive evidence for the selected blocks. The experiment leaves the effects of joint training and the relationship to detection AP unresolved.

\section{Discussion}
T-Agree gave the visual backbone little capacity when all modules competed for the same budget. Its off-diagonal average measures how well gradients align across batches. BERT showed the strongest alignment in the saved probes. The root-mean-square (RMS) divisor also multiplies each matrix's Frobenius-normalized score by the square root of its area. The resulting selection concentrated capacity in BERT and in feed-forward matrices. Changing the divisor substantially changed the allocation for both the projected and full gradients. The fitted projection retained more scoring energy in BERT than in Swin. Removing that projection under the original divisor moved very few selections.

Gradient Norm recovered much of the target AP gap on the matched seeds using only target gradients. Transfer used a donor archive, and the replay showed that its backbone allocation depended on the donor mix. Within tasks, a greater relative Swin shortfall tracked a larger target AP deficit. Omitting Aquarium weakened that association. On EgoHands, the target AP difference was especially large at strict IoU thresholds. The policies varied several properties of the mask together, so the paired AP differences apply to the full placements.

The isolated-adapter experiment tests selection within a module. For each sampled pair, the top-third candidate gave lower loss after training alone. Global placement also requires comparing scores across modules and accounting for the effects of training the selected matrices together. The mask replays quantify how the divisor changes allocation across modules. The short-horizon loss results describe only individual adapters. The initialization calculation offers a separate perspective: standard LoRA starts with a random input basis, so its initial gradient depends on the full weight gradient. T-Agree uses its fitted basis during selection only.

\textbf{Hypothesized remedies and testable predictions.}
The replays motivate tests of a Frobenius divisor and zone-specific budgets at the same total parameter cost. The Frobenius divisor gave Swin a larger share in the saved probes. A zone-specific budget would constrain allocation across modules and preserve the candidate order within each module. For both hypotheses, the original recipe and matched seeds would let us test for higher target AP with COCO AP retention within the prespecified one-point margin. A larger Swin share without a target AP gain would count against the proposed mechanism. These predictions concern untrained allocations. The initialization analysis also motivates testing a score based on LoRA's first update.

\subsection{Scope of the diagnosis}
The score replays isolate the effects of the ranking formula on the saved gradients. In the trained comparisons, mask properties change together. The paired AP differences measure the effects of complete placements. The regressions describe associations with backbone share, matrix count and matrix family. The fixed-prompt protocol establishes the measured gradient asymmetry under a common vocabulary. The architecture, images and detection loss jointly determine those gradients. The first-step derivation concerns the initialized gradient and a local loss approximation. Appendix~\ref{app:initialization} gives the dependence on AdamW.

The four targets form two related pairs and share a donor archive. Paired-seed intervals condition on these targets and the archive. The task-level intervals reflect variation across the four targets. Probe overlap limits the evidence for independent-sample repeatability. COCO AP retention covers the active adapter on 78 supported categories from the 700-image COCO set. The detector's prior exposure to related images is unknown. The trained evidence compares sparse placements at a fixed budget across 60 runs. The Frobenius and zone-budget hypotheses remain training questions, as do comparisons with dynamic-rank methods and trained random placements.

\section{Conclusion}
In Grounding DINO-T, the value of frozen-gradient agreement depended on the decision it was used to make. In the exploratory comparison on two datasets, we trained isolated adapters drawn from the top and bottom score thirds within each module. With one seed and 100 updates, the top-third matrix gave lower held-out detection loss in all eight pairs. The full-mask runs measured detection AP. When all modules competed for a common budget, T-Agree allocated just 2.4\% to Swin. Replaying selection showed that the normalization divisor changed these masks far more than the fitted projection did. The prespecified Transfer comparator improved mean target AP at a cost in COCO AP retention, with substantial uncertainty across the four targets. The target-only Gradient Norm control approached Transfer's mean target AP on their matched runs. The trained masks differed in several respects, so the AP comparisons cannot isolate the effect of shifting capacity to Swin. For this detector, evidence that a score distinguishes individual matrices within a module is insufficient to justify using its numerical scale to allocate capacity across modules.

\appendix
\section{Evaluation and probe sampling}\label{app:evidence}
\renewcommand{\thetable}{A.\arabic{table}}\setcounter{table}{0}
\renewcommand{\thefigure}{A.\arabic{figure}}\setcounter{figure}{0}
\renewcommand{\theHtable}{appA.\arabic{table}}\renewcommand{\theHfigure}{appA.\arabic{figure}}
\textbf{Probe overlap.} Table~\ref{tab:atlascheck} gives the counts for replicate pairs $(1,2)$, $(1,3)$ and $(2,3)$. Two different frames can belong to the same capture, so the number of shared groups can exceed the number of identical images. The four-domain low-overlap analysis and the seven-domain permutation analysis are exploratory.
\begin{table*}[t]
\centering\small\setlength{\tabcolsep}{2.6pt}
\caption{\textbf{Probe repeatability in eight domains.} $N$ is the labeled training pool. Images/probe equals $8m$. The final columns give residual Spearman correlations averaged across the three replicate pairs after subtracting the corresponding statistic's replicate-matched donor ranking.}
\label{tab:atlascheck}
\renewcommand{\arraystretch}{1.10}
\begin{tabular*}{\linewidth}{@{\extracolsep{\fill}}lrrccccc@{}}
\toprule
 & & & & \multicolumn{2}{c}{Shared counts} & \multicolumn{2}{c}{\shortstack{Residual\\Spearman}}\\
\cmidrule(lr){5-6}\cmidrule(lr){7-8}
Domain & $N$ & \shortstack{Class\\count} & \shortstack{Probe\\images} & Images & Groups & T-Agree & \shortstack{Grad.\\Norm}\\
\midrule
AerialDrone & 52 & 5 & 48 & 45/44/44 & 45/44/44 & 0.929 & 0.977\\
Aquarium & 448 & 7 & 128 & 32/43/38 & 32/43/38 & 0.539 & 0.636\\
ASL Letters & 1,000 & 26 & 128 & 16/17/18 & 32/33/35 & 0.908 & 0.980\\
BCCD & 255 & 3 & 128 & 61/58/67 & 61/58/67 & 0.915 & 0.957\\
EgoHands & 1,000 & 4 & 128 & 14/22/14 & 36/35/37 & 0.865 & 0.690\\
Pothole & 465 & 1 & 128 & 38/34/36 & 38/34/36 & 0.872 & 0.837\\
Shellfish & 407 & 3 & 128 & 36/42/47 & 36/42/47 & 0.866 & 0.884\\
ThermalDogs & 142 & 2 & 128 & 116/115/116 & 111/109/111 & 0.860 & 0.981\\
\bottomrule
\end{tabular*}
\end{table*}

\textbf{Replication.} The numerical supplement gives the common two-seed means for all four methods and the individual outcomes underlying Table~\ref{tab:secondary}. One interrupted ASL run resumed from its saved adapter weights, AdamW moments, learning-rate schedule, sampler position and random-number state. Excluding that pair gave $-2.85$ target AP and $+0.48$ retention, with tasks weighted equally.

\textbf{Repeatability checks.} T-Agree residual correlations ranged from 0.54 on Aquarium to 0.93 on AerialDrone. Mean within-domain mask overlaps ranged from 0.55 on Aquarium to 0.98 on BCCD, compared with a median of 0.17 for 500 pairs of random masks. Removing one eligible donor at a time gave a mean residual rank correlation of 0.84--0.85 across 52 comparisons. Removing AerialDrone from the donor pools and the repeatability statistic gave 0.83, above all 10,000 permutations in that restricted comparison.

\textbf{Donor aggregation.} We replayed both learned Transfer masks from committed scores and repeated selection after averaging raw scores within each donor and then equally across the same six eligible domains. Using raw scores gave 3.1\% Swin on the aquatic tasks and 15.5\% on the hand tasks, compared with 13.1\% and 11.3\% using percentile midranks. The conversion therefore increased Swin share for one pool and decreased it for the other. Percentiles limit differences in score scale across donors. The ranking that results still depends on their ordering of candidate matrices.

\textbf{Paired evaluation.} Transfer led on AP50 in all four tasks and on test-only AP in all tasks with full vocabulary support. The ASL test split lacked E and L, so the metric covering all 26 letters uses the pooled set. Leaving one task out at a time shifted the T-Agree-minus-Transfer mean target effect to between $-3.66$ and $-2.10$ AP and the retention effect to between $+0.12$ and $+0.69$ AP.

\textbf{Cost of mask selection.} On the two-T4 setup, a target probe took 0.82--0.95 hours on average across the four task-specific means. Of the 60 adaptations, 31 had a complete timing record for a single uninterrupted run from the first to the last update. Their task means ranged from 2.6 to 3.5 hours. Choosing a mask by target gradients therefore cost about one-quarter to one-third of an 800-update adaptation. Building the donor archive took 11 hours summed over 16 probes, after which its rankings could be reused for each eligible target.

\textbf{Published ODinW context.} In their published ODinW comparison, Liu et al.~\cite{grounding} report the mean AP in Table~\ref{tab:odinw-context} (their Table 4). The GLIP-T row uses Objects365, GoldG and Cap4M pretraining. The Grounding DINO-T row uses Objects365 and GoldG. These numbers describe the benchmark's own datasets and shot regimes. Within our four evaluation sets, frozen AP alone ranged from 0.27 on EgoHands to 38.56 on Shellfish (Table~\ref{tab:data}). We therefore compare placements within the same task, split and training budget.

\begin{center}\small
\captionsetup{hypcap=false}
\captionof{table}{Published benchmark AP on ODinW.}
\label{tab:odinw-context}
\begin{tabular}{lrr}\toprule
Published benchmark & Few-shot & Full-shot\\\midrule
GLIP-T & 38.9 & 62.6\\
Grounding DINO-T & 46.4 & 70.7\\\bottomrule
\end{tabular}
\end{center}

\textbf{Class and size breakdowns.} The supplement reports class and COCO area AP per seed, retaining undefined cells for strata with no positives. On EgoHands the five-seed mean T-Agree/Transfer AP was 29.75/35.15 for medium hands and 70.19/75.47 for large hands. Only four annotated hands were small. ASL contained no small boxes and one medium box in the entire evaluation set. Its per-letter Transfer AP ranged from 2.74 for X to 74.88 for Z. For C, T-Agree gave 6.25 versus 21.23 for Transfer. These class slices have limited support and were examined after the main comparison.

\textbf{What went wrong on EgoHands?} We retained nonignored COCO-format EgoHands detections at score $\geq0.5$ and evaluated category-specific matches at IoU 0.50 with the usual limit of 100 detections per image and class. For each unmatched detection we checked, in order, overlap with a correct-class box at IoU $\geq0.5$ (duplicate), another class at $\geq0.5$ (class confusion), a correct class at $\geq0.1$ (localization), another class at $\geq0.1$ (class and localization), then background. The priority makes the categories disjoint (Table~\ref{tab:ego-errors}). Counts depend on confidence calibration, and this breakdown does not estimate the counterfactual AP recovered by correcting an error.

\begin{figure*}[t]
\centering\includegraphics[width=.80\textwidth]{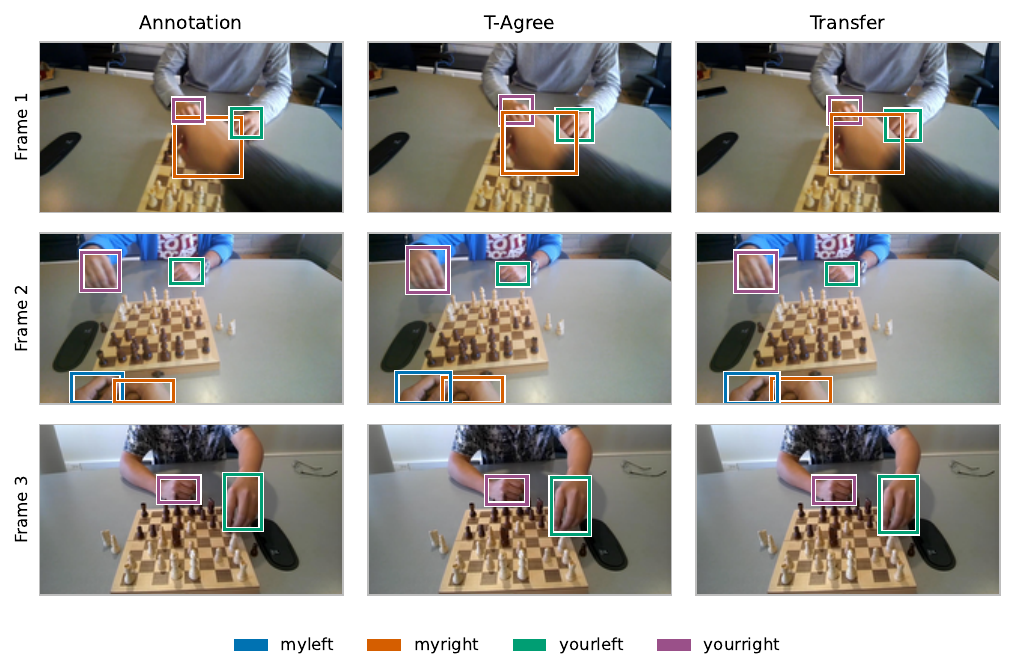}
\caption{Predictions on the first three EgoHands evaluation images, selected in numerical order~\cite{egohands}. At seed 42, both adapters identify the annotated classes in these frames. Placement also affects box extent, which matters for high-IoU AP. Colors denote the literal categories. Predictions are displayed at score $\geq0.5$. Images by Bambach et al., from the ODinW EgoHands distribution (\href{https://creativecommons.org/licenses/by/4.0/}{CC BY 4.0} in the distributed annotations). Boxes and labels are overlaid for this study.}
\label{fig:examples}
\end{figure*}

\begin{center}\small
\captionsetup{hypcap=false}
\captionof{table}{EgoHands matches and error counts at a confidence score of at least 0.5.}
\label{tab:ego-errors}
\begin{tabular}{lrr}\toprule
Mean count per 215 frames & T-Agree & Transfer\\\midrule
Matched detections & 546.8 & 577.6\\
Duplicate & 0.0 & 0.0\\
Class confusion & 29.2 & 21.4\\
Localization & 5.8 & 6.4\\
Class and localization & 1.4 & 1.4\\
Background & 0.6 & 4.2\\\bottomrule
\end{tabular}
\end{center}
With 667 annotated hands, Transfer found about 31 more hands per seed at this operating point and produced fewer wrong-class matches. Its higher background count illustrates the dependence of the comparison on the operating point. Figure~\ref{fig:examples} shows box geometry before aggregating scores across frames.

\begin{figure*}[t]
\centering\includegraphics[width=.88\textwidth]{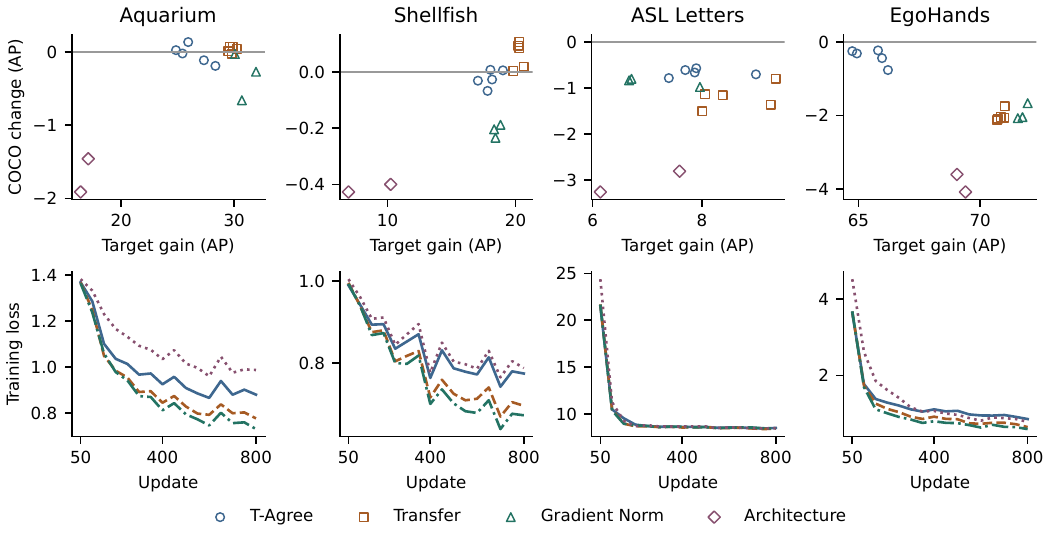}
\caption{\textbf{Detection accuracy after training and loss during adaptation.} Top, target AP gain over frozen versus COCO AP change for each of the 60 adapters after 800 updates. Bottom, training loss in consecutive nonoverlapping windows of 50 updates, averaged over seeds 42 and 100 for every method. Top-row panels use task-specific scales for both target gain and COCO change. Observed COCO changes span 0.53 AP on Shellfish and 3.85 AP on EgoHands. Bottom-row panels share the update axis and use task-specific loss scales.}\label{fig:trajectories}
\end{figure*}

\textbf{Decision thresholds.} The primary test concerns superiority of T-Agree on target AP with retention protected. Secondary tests concern whether Transfer loses acceptably little on both metrics. All contrasts below are T-Agree minus Transfer. Table~\ref{tab:thresholds} uses one-sided 95\% paired-seed bounds.
\begin{center}\begin{minipage}{\linewidth}\centering\small
\captionsetup{hypcap=false}
\captionof{table}{Prespecified decision rules and observed outcomes.}
\label{tab:thresholds}
\begin{tabular}{lccc}\toprule
Criterion & 0.5 AP & 1 AP & 2 AP\\\midrule
Joint primary benefit$^a$ & --- & Fails & ---\\
Transfer noninferiority$^b$ & Fails & Passes & Passes\\
Equivalence on both metrics$^c$ & Fails & Fails & Fails\\\bottomrule
\end{tabular}\\[4pt]
\footnotesize
$^a$Lower bounds must exceed 0 on target and $-1$ on retention.
$^b$Both upper bounds must be below the stated margin.
$^c$Both central 90\% intervals must lie inside the symmetric margin.
\end{minipage}\end{center}

\section{Initialization and the first optimizer update}\label{app:initialization}
\renewcommand{\theequation}{B.\arabic{equation}}\setcounter{equation}{0}
\renewcommand{\theHequation}{appB.\arabic{equation}}

Equation~\ref{eq:init-main} gives the expected squared initial gradient of $B$. For the first AdamW step, let $h=\nabla_B L=(\alpha/r)gA^\top$, let $q$ be the common multiplier from clipping the global gradient norm to one, and let $\eta$ be the first learning rate. With moments initialized to zero, bias-corrected AdamW gives $\hat m=qh$ and $\sqrt{\hat v}=q|h|$ elementwise. The first-order contribution of $B$ to reducing the same batch loss is therefore
\begin{equation}
 -\langle h,\Delta B\rangle
 =\eta\sum_{a,b}\frac{q h_{ab}^2}{q|h_{ab}|+\epsilon},
 \qquad \epsilon=10^{-8}.
 \label{eq:adam}
\end{equation}
For coordinates large relative to $\epsilon$ after clipping, this approaches $\eta\|h\|_1$. The decoupled decay on $B$ vanishes at zero, and $\nabla_A L=0$ makes decay on $A$ irrelevant to the first-order loss change. The clipping multiplier depends on the full selected mask. The archive retains gradient norms, singular values and scalar cross-products. Computing Eq.~\ref{eq:adam} for random draws of $A$ requires the entries of the gradient matrix, which those summaries cannot reconstruct. Equation~\ref{eq:init-main} is the sensitivity for the gradient-descent approximation.

\section{Exploratory models}\label{app:models}
\renewcommand{\thetable}{C.\arabic{table}}\setcounter{table}{0}
\renewcommand{\theHtable}{appC.\arabic{table}}
\textbf{Variation across tasks.} For the 20 primary paired differences we fit $D_{ds}=\mu+u_d+\epsilon_{ds}$, with a random intercept for task and seed variation nested within task. Balanced restricted maximum likelihood estimated between-task and within-task SDs of 1.92 and 1.00 for target AP and 0.79 and 0.19 for retention. With five seeds per task the $t$ intervals on three degrees of freedom coincide with those computed from the four task means.

\textbf{Breadth and composition.} We centered outcomes and predictors within each of the 20 task--seed groups, each containing two to four trained policies (Table~\ref{tab:reg}). Swin share had the strongest single-predictor association with target AP, $+3.20$ points per ten percentage points of budget (within-group $R^2=0.50$). Its slope was $+3.69$ after adjustment for BERT share, feed-forward share and matrix count. 

\begin{center}\begin{minipage}{\linewidth}
\centering\small
\captionsetup{hypcap=false}
\captionof{table}{Within-task, within-seed slopes across 60 runs. Units are AP points per ten matrices or ten percentage points of budget. Single fits use one predictor at a time. The joint fit includes all four.}
\label{tab:reg}
\begin{tabular}{lrrrr}\toprule
 & \multicolumn{2}{c}{Target AP} & \multicolumn{2}{c}{COCO change}\\
Predictor & Single & Joint & Single & Joint\\\midrule
Swin share & 3.20 & 3.69 & 0.06 & $-0.30$\\
Matrix count & $-0.09$ & 1.14 & $-0.14$ & 0.24\\
BERT share & 0.36 & 0.22 & 0.23 & 0.55\\
Feed-forward share & 0.25 & 3.15 & 0.28 & $-0.13$\\\bottomrule
\end{tabular}
\end{minipage}\end{center}

The joint models explain 67\% of centered target AP variation and 80\% of centered retention variation. Matrix count changes sign after adjustment. The feed-forward coefficient increases from $0.25$ to $3.15$ when the other variables are held fixed. The centered, standardized design has condition number 14.7. The coefficients summarize structural covariation across the trained masks, which change breadth, zone, and family together.

\section*{Data and code availability}
Version~1.1.0 of the study release contains the implementation, 60 adapter masks and their evaluation results, scores from all 36 frozen-gradient probes, resampling draws, and the single-block diagnostic data. It also contains the CPU scripts for reproducing the numerical tables and figures. The release is archived on Zenodo~\cite{reproducibilityData} (\url{https://doi.org/10.5281/zenodo.24688516}) and available from the tagged GitHub release at \url{https://github.com/IliyaJz/grounding-dino-lora-placement/releases/tag/v1.1.0}. The ancillary files include the diagnostic outcomes and scatterplot replay.

The full prediction export (549~MiB) and training recovery archive (2.05~GiB) are maintained separately in versioned private storage because of their size. Requests for those archives may be directed to the corresponding author.

\FloatBarrier
\begingroup
\small\raggedright
\bibliographystyle{elsarticle-num}
\mathchardef\UrlBigBreakPenalty=10000
\bibliography{references}
\endgroup

\end{document}

%% file: author-details.tex
\newcommand{\studyAuthors}{Iliya Jafarizadeh\textsuperscript{1}\quad
  Amir Mahdi Sajjadi\textsuperscript{2}\quad
  Sayeh Mirzaei\textsuperscript{1,*}}
\newcommand{\studyAffiliations}{%
  \textsuperscript{1}School of Engineering Science, College of Engineering, University of Tehran, Tehran, Iran\\
  \textsuperscript{2}Department of Mathematical Sciences, Sharif University of Technology, Tehran, Iran}
\newcommand{\studyContacts}{%
  \href{mailto:iliya.jafarizadeh@ut.ac.ir}{\nolinkurl{iliya.jafarizadeh@ut.ac.ir}}\quad
  \href{mailto:amir.sajjadi06@sharif.edu}{\nolinkurl{amir.sajjadi06@sharif.edu}}\quad
  \textsuperscript{*}Corresponding author:
  \href{mailto:s.mirzaei@ut.ac.ir}{\nolinkurl{s.mirzaei@ut.ac.ir}}}